\documentclass[9pt,twocolumn,letterpaper]{extarticle}
\usepackage{anyfontsize}
\usepackage{balance}
\usepackage{flushend}
\usepackage{amsmath}
\usepackage{graphicx}
\usepackage[utf8]{inputenc}
\usepackage[T1]{fontenc}
\usepackage{csquotes}
\usepackage[square,sort,comma,numbers]{natbib}
\usepackage{nopageno} 
\usepackage{times}
\usepackage[hang,flushmargin]{footmisc} 
\usepackage[compact]{titlesec}
\usepackage{graphicx,subcaption}

\newlength\titlebox 					
\titlespacing*{\section}{0pt}{6pt}{-9pt}
\titlespacing*{\subsection}{0pt}{0pt}{-9pt}
\titlespacing*{\subsubsection}{0pt}{0pt}{-9pt}

\usepackage[acronym]{glossaries}
\usepackage{url}
\usepackage{booktabs}       

\newacronym{ml}{ML}{Machine Learning}
\newacronym{llm}{LLM}{large language model}
\newacronym{sota}{SotA}{state-of-the-art}
\newacronym{nlp}{NLP}{natural language processing}
\newacronym{ai}{AI}{Artificial Intelligence}
\newacronym{dl}{DL}{deep learning}
\newacronym{rl}{RL}{Reinforcement Learning}
\newacronym{gai}{GenAI}{Generative AI}
\newacronym{cot}{CoT}{chain-of-thought}
\newacronym{asi}{ASI}{artificial superintelligence}
\newacronym{agi}{AGI}{artificial general intelligence}
\newacronym{laws}{LAWS}{lethal autonomous weapon systems}
\newacronym{av}{AV}{autonomous vehicle}
\newacronym{nasa}{NASA}{National Aeronautics and Space Administration}
\newacronym{nn}{NN}{Neural Network}
\newacronym{ann}{ANN}{Artificial Neural Network}
\newacronym{bdi}{BDI}{Belief-Desire-Intention}
\newacronym{oecd}{OECD}{Organisation for Economic Co-operation and Development}
\newacronym{rlhf}{RLHF}{Reinforcement Learning from Human Feedback}
\newacronym{rho}{RHO}{responsible human oversight}
\newacronym{hutair}{HuTAIR}{Human-Transparency-Audit-Interpretability-Recaliberation}
\newacronym{hic}{HiC}{human-in-command}
\newacronym{hitl}{HitL}{human-in-the-loop}
\newacronym{hotl}{HotL}{human-on-the-loop}
\newacronym{dbp}{DBP}{digital battery passport}
\newacronym{bpp}{BPP}{battery pathway prediction}
\newacronym{bp}{BatteryPass-12K}{}
\newacronym{gba}{GBA}{global battery alliance}
\newacronym{soc}{SoC}{state-of-charge}
\newacronym{gpt}{GPT}{generative pretrained transformer}
\newacronym{soh}{SoH}{state-of-health}
\newacronym{rmse}{RMSE}{root-mean-squared error}
\newacronym{acltd}{ACL (TD)}{average cycle life (training data)}
\newacronym{mape}{MAPE}{mean absolute percentage error}
\newacronym{mit}{MIT}{Massachusetts Institute of Technology}
\newacronym{trmse}{TRMSE}{trimmed root-mean-squared error}
\newacronym{tmape}{TMAPE}{trimmed mean absolute percentage error}
\newacronym{dcot}{domain-CoT}{domain chain-of-thought}
\newacronym{moe}{MoE}{mixture-of-experts}
\newacronym{slm}{SLM}{small language model}

\title{\vspace{-0.5cm}\textbf{\fontsize{18}{18}\fontfamily{phv} \selectfont The First One Cycle: Language-Based Battery Cycle Life Prediction} }

\author{Tosin Adewumi,$^{k b}$* Martin Karlsson,$^{b}$ and Marcus Liwicki$^{k}$ \\
$^{k}$Machine Learning Group \\
$^{b}$Research Centre for Advanced Battery Technology (RECAT)\\
Luleå University of Technology, Sweden \\
\texttt{firstname.lastname@ltu.se}}

\date{}
\begin{document}
\maketitle

\section*{\fontsize{12}{12}\selectfont ABSTRACT}
We introduce \acrfull{dcot}-as-Prefix for predicting battery cycle life with \acrshort{llm}s.
It uses \acrlong{cot} reasoning and incorporates battery domain knowledge.
Accurately predicting cycle life using the first few cycles is a challenging task and more so using only the first one cycle.
We demonstrate model performances using only the first one cycle and 13 features in comparative analysis of different sizes of \acrshort{llm}s across 8 closed and open models using the 2 test sets from the benchmark \acrshort{mit} dataset.
The \acrshort{llm}s include \acrshort{gpt}-6.0 Sol (\textit{Light}), \acrshort{gpt}-6.0 Sol (\textit{Max}), \acrshort{gpt}-6.2 Sol (\textit{Light}), \acrshort{gpt}-6.2 Sol (\textit{Max}), Kimi K3.1 Pro, Mistral-Large-4-1T-A52B, Qwen3.8 27B, and \acrshort{gpt}-OSS-20B.
The results show that, while it is a very challenging task, \acrshort{gpt}-6.2 Sol (\textit{Max}) has the best average performance of 287 cycles \acrshort{rmse} and 27.33\% \acrshort{mape}.
We perform additional studies to show that non-parameterised (contextual) knowledge improves performance and non-\acrshort{cot} prompting has worse performance.
We also differentiate between \textit{thinking} and \textit{domain-thinking} and we publicly
release the evaluation artifacts, including the \acrshort{cot} reasoning behind the predictions.

\section*{\fontsize{12}{12}\selectfont Keywords}
\acrshort{llm}s, Battery, Cycle life, \acrshort{nlp}

\section{\fontsize{12}{12}\selectfont Introduction}
\label{intro}

Battery cycle life, or end of (first) life, is the number of (charge-discharge) cycles before reaching about 80\% of nominal capacity (or \acrfull{soh}) of the battery \cite{severson2019data}.
Its prediction is essential for improving battery design, manufacturing and pathway prediction \cite{tan2026pretrained}.
Time, materials and other resources can be saved from accurate, early cycle life predictions, given that traditional methods are challenging because of the months or years involved in degradation studies in the battery industry \cite{saha2009comparison,nuhic2013health,severson2019data}.
Typically, early cycle life prediction with relatively decent accuracy requires  data corresponding to at least 25\% capacity degradation from degradation studies or specialized measurements   \cite{saha2009comparison,nuhic2013health,zhang2018lithium,zhang2018long}.
Hence, early cycle life prediction or forescasting using only the first one cycle, when degradation has hardly begun, appears to be a very challenging task.

In recent years, \acrlong{llm}s (\acrshort{llm}s) have demonstrated increasing capability across different tasks, including time series analysis \cite{chen2025cot4ders,adewumi2026batterypass}, making them applicable in battery cycle life prediction \cite{tan2026pretrained,zhou2023one}.
A \acrfull{llm} is a trained deep model that estimates probability distribution over a sequence of tokens for prediction \cite{brown2020language,kojima2022large}.
Data that is available from battery aging tests, after the formation stage of a battery life cycle, are valuable for training \acrshort{llm}s or performing inference in this regard \cite{adewumi2026rock}.

\begin{figure}[t!]
\centering
\includegraphics[width=0.5\textwidth]{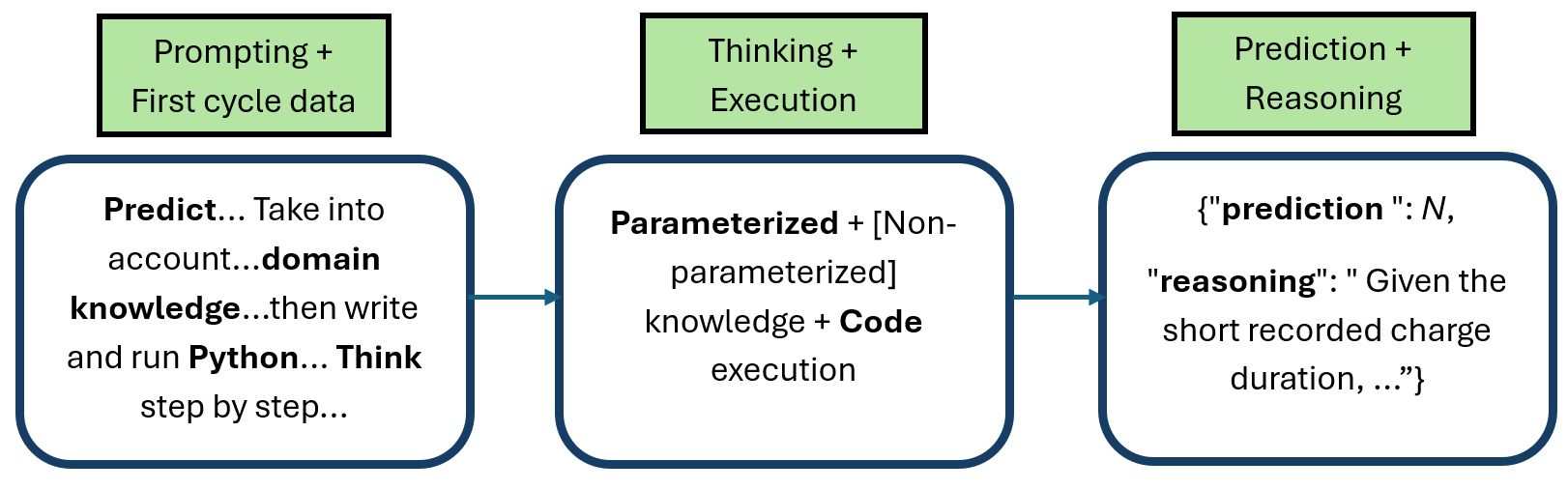}
\caption{Pipeline of \acrshort{dcot}-as-Prefix: First, the well-defined prompt is supplied. Second, the \acrshort{llm} thinks using parameterised and, optionally, non-parameterised knowledge before code execution.
Third, it outputs a JSON with the cycle life and reasoning.}
\label{domaincotasprefix}
\end{figure}

The research question we address is "\textbf{How well do \acrshort{llm}s predict battery cycle life using only the first one cycle?}"
To address the question, we introduce \textit{\acrfull{dcot}}-as-prefix — a step by step reasoning that captures battery domain knowledge.
Its pipeline is depicted in Figure \ref{domaincotasprefix}.
This follows from observations from other works that including \acrfull{cot} prompting, where an \acrshort{llm} is asked for a series of intermediate reasoning
steps, has been shown to improve model performance \cite{wei2022chain,kojima2022large}.
\acrshort{cot} is especially suitable for commonsense reasoning and symbolic manipulation.
We evaluate 8 leading \acrshort{llm}s and perform ablations studies on 2 test sets of the \acrfull{mit} battery dataset \cite{severson2019data}.
The key contributions of our work are the following.

\begin{itemize}

\item We introduce a simple prompt strategy: \acrfull{dcot} reasoning, where we combine battery domain knowledge, step-by-step thinking, and code execution as prompt to improve model performance.    
    
\item We provide comparative insight to the generalisation capabilities of different \acrshort{sota} \acrshort{llm}s in one-shot learning, using only the first one cycle and only 13 features.

\item We demonstrate that \acrshort{gpt}-6.0 Sol (\textit{Max}) has the best performance among those evaluated and confirm that non-parameterised (contextual) knowledge aids performance.
    
\end{itemize}

The scope of this work is on early (short-term) prediction, which is useful for cell screening and quality control in industrial manufacturing and pack design before batteries do heavy work \cite{kuang2026early}.
The rest of this paper is structured as follows.
Section \ref{related} briefly discusses related work in the literature.
Section \ref{method} describes details of the methodology, including models, datasets and metrics.
Section \ref{result} presents and discusses the results using tables and plots, in addition to ablation studies and qualitative examples of model reasoning.
Section \ref{conclusion} highlights the main points of the study and recommendations for future work.

\section{\fontsize{12}{12}\selectfont Related Work}
\label{related}

Battery \acrshort{soh} is usually estimated since it is difficult to measure directly \cite{roman2021machine,feng2024gpt4battery}.
This makes it analogous to time series forecasting, as expressed in Equation 1, where the next prediction of $\widehat{{Y}}_{T:T + H}$, is conditioned on historical data with a time length of \textit{T} and \textit{C} channel.

\begin{equation*}{\widehat {\mathbf{Y}}_{T:T + H}} = \left\{ {{{\hat y}_{T + 1}},{{\hat y}_{T + 2}}, \ldots ,{{\hat y}_{T + H}}\mid {{\mathbf{X}}_{1:T}}} \right\}\tag{1}\end{equation*}

Where ${{X}}_{1:T}$ is given by,

\begin{equation*}{{\mathbf{X}}_{1:T}} = \left\{ {{x_1},{x_2}, \ldots ,{x_T}} \right\} \in {{\mathbf{R}}^{C \times T}}\tag{2}\end{equation*}

\cite{zhou2023one} showed that a language pre-trained transformer model can be adapted to time series tasks with almost no change.
In their work, they utulised \acrshort{gpt}-2 \cite{radford2019language} by freezing the self-attention blocks and the feedforward neural networks (FFN) while finetuning.
Indeed, battery degradation knowledge, to different degrees, is contained in \acrshort{llm}s, according to
\cite{lai2025battery} and \acrshort{llm}s can process structured prompts — including battery data descriptions, instructions, and statistics.
\cite{jin2024time} introduced TIME-\acrshort{llm} by keeping the language backbone intact while repurposing \acrshort{llm}s for general time series forecasting.
The two key components in their framework are (1) reprogramming the input time series into text representations since they are more natural for \acrshort{llm}s and (2) augmenting the input context with declarative prompts called prompt-as-prefix (PaP).
Indeed, carefully-written prompt instructions have been shown to improve performance \cite{joel2026survey, adewumi2024instruction}.
They identified 3 key components for effective prompts: (1) dataset context, (2) task instruction, and (3) input statistics.

In another study, \cite{wong2026prognostics} considered \acrshort{llm}s as generalist models, where they demonstrated their application in both few-shot and zero-shot learning for battery health degradation forecasting without fine-tuning but by supplying the following features: temperature, current, cycling settings, duration, and capacity.
They identified two methods for data-driven Li-ion batteries \acrshort{soh} forecasting: one with consideration of future operational conditions and the other without such consideration.
While their prompt template used step-by-step reasoning as a requirement, it does not require domain knowledge nor extract the reasoning and it asks the \acrshort{llm} to return the prediction just as a decimal number in a given range, which is not the best approach, given that \acrshort{llm}s are not native numeric predictors, as they themselves acknowledged \cite{jin2024time,tan2026pretrained,wong2026prognostics}

In \cite{tan2026pretrained}, where they introduced pretrained battery transformer (PBT) in 2 forms (general and specialized models), cycle life prediction of a new battery is done from voltage–current data from the first 100 charge–discharge cycles.
In the work by \cite{zhang2023comparative}, they also used 100 cycles and 33 features for early cycle life predictions, just as \cite{li2021one} used a deep learning model for cell-specific predictions from just 100 cycles.
Meanwhile, \cite{liu2026stl} introduced a decomposition framework that isolates seasonal cyclic aging and monotonic trend degradation in batteries and \cite{eivazi2026flowbatt} introduced FlowBatt that uses a diffusion transformer (DiT) backbone
for degradation trajectory modeling.
A challenge in comparing some of the works is that
different works select different features for model predictions, making it difficult to make fair comparisons.

\section{\fontsize{12}{12}\selectfont Methodology}
\label{method}

We evaluated 8 leading \acrshort{llm}s before ablation studies on the best performing model on (1) performance degradation of non-\acrshort{cot} and (2) improvement with online non-parameterised knowledge.
We used the first one cycle and 13 features in the primary and secondary test sets of the \acrshort{mit} dataset \cite{severson2019data}: discharge\_capacity, charge\_capacity, discharge\_energy, charge\_energy, dc\_internal\_resistance, temperature\_maximum, temperature\_average, temperature\_minimum, energy\_efficiency, charge\_throughput, energy\_throughput, charge\_duration, and voltage.
To ensure model self-consistency, experiments were conducted 5 times and average (and standard deviation) results reported.
We publicly release the evaluation artifacts.\footnote{https://github.com/LTU-Machine-Learning/battery\_firstcycle}
Prediction of battery cycle life can provide guidance on battery pathway, i.e. whether a battery is still relevant for primary usage, second life as an energy storage system (ESS) or recycling \cite{preger2020degradation}.


\subsection{The \acrfull{dcot}}

Since \acrshort{llm}s are language-based at the core rather than calculators, more reliable numerical predictions usually come from certain considerations, including enforcing structured reasoning, providing anchor data, and offloading actual math to an external tool or programming.
Hence, our prompt follows best practices of being clearly explicit and specific.
It is noteworthy that recent frontier models do not rely on manual hyper-parameter setting or need heavy-handed role playing, which can restrict the performance of the model by constraining their generalisability \cite{adewumi2026batterypass}.\footnote{claude.com/resources/articles/best-practices-for-prompt-engineering}
Below are the \acrshort{dcot} prompt and the plain non-\acrshort{cot} variant for comparison.
We include that the \acrshort{llm} should not use the barcode and
charging protocol to match a published record to avoid directly lifting the values from a web search.

\begin{quote}
\textbf{\acrshort{dcot} prompt}

The attached data is based on batteries manufactured by A123 Systems, model APR18650M1A with 1.1 Ah nominal capacity and nominal voltage of 3.3 V.

Predict the early cycle life estimate (i.e. the number of cycles until 80\% of nominal capacity) after carefully analysing the provided information and data.
Take into account any relevant trend, Physics, Chemistry and domain knowledge of the battery cell then write and run Python code to make the forecast as a numeric value with no text around it.
Output only valid JSON with no preamble and begin with an opening brace: \{.
Think step by step before the predictions and provide your reasoning in a field in the JSON output.
Do not use the barcode and charging protocol to match a published record.

<Data>
\end{quote}

\begin{quote}
\textbf{non-\acrshort{cot} prompt}

The attached data is based on batteries manufactured by A123 Systems, model APR18650M1A with 1.1 Ah nominal capacity and nominal voltage of 3.3 V.

Predict the early cycle life estimate (i.e. the number of cycles until 80\% of nominal capacity).
Do not use the barcode and
charging protocol to match a published record.

<Data>
\end{quote}

\subsection{Models}

We evaluated 4 versions of the closed frontier \acrshort{gpt} models from OpenAI\footnote{OpenAI app with Edu licence} and 4 open-weight models on HuggingChat\footnote{https://huggingface.co/chat/} alongside a baseline defined in the literature \cite{severson2019data}.
The baseline is \acrfull{acltd}, which is 652.
It is the average of all cycle lives in the training data of the \acrshort{mit} dataset.
The models are (1) \acrshort{acltd}, (2) \acrshort{gpt}-6.0 Sol (\textit{Light}), (3) \acrshort{gpt}-6.0 Sol (\textit{Max}), (4) \acrshort{gpt}-6.2 Sol (\textit{Light}), (5) \acrshort{gpt}-6.2 Sol (\textit{Max}), (6) Kimi-K3.1-Pro
2.8T \acrfull{moe} with 1 million context, (7) Mistral-Large-4-1T-A52B - multimodal 1 trillion \acrshort{moe} with 1 million context, (8) Qwen3.8 27B with 262 thousand context, and 
(9) \acrshort{gpt}-OSS-20b - an open model from OpenAI.
The difference between \textit{Light} and \textit{Max} is that \textit{Max} uses more reasoning capability and costs more.




\subsection{Data}

The \acrshort{mit} dataset contains 124 commercial lithium-ion cells cycled to failure under one- or two-step fast-charging conditions with cycle lives ranging from 150 to 2,300  (average of 806 with standard deviation (SD) of 377) using 72 different fast-charging conditions from batteries manufactured by A123 Systems, model APR18650M1A, 1.1 Ah nominal capacity and nominal voltage of 3.3V \cite{severson2019data}.
The data is divided into train, primary test (43 samples) and secondary test (40 samples).


    


    



\subsection{Metrics}

We follow common practice and use the \acrfull{rmse} with units of cycles and \acrfull{mape}, as represented by Equations 3 and 4, respectively \cite{severson2019data,tan2026pretrained}.

\begin{equation*}
\acrshort{rmse} = \sqrt{\frac{1}{n} \sum_{i=1}^{n} (y_i-\hat{y_i})^2} \tag{3}
\end{equation*}

\begin{equation*}
\acrshort{mape} = \frac{100}{n} \sum_{i=1}^{n} \left|\frac{y_i-\hat{y_i}}{y_i}\right|
\tag{4}
\end{equation*}

where $y_i$, $\hat{y_i}$ and $n$ are the observed cycle life, predicted cycle life and total number of samples, respectively. 

We also implemented trimmed \acrshort{rmse} (\acrshort{trmse}) and trimmed \acrshort{mape} (\acrshort{tmape}), which both use similar formulae as described but after removing a fraction of the most positive and most negative outliers before calculating the mean.
This is because a few wild outliers can dominate and distort model comparisons; thus trimming keeps the metrics focused on typical fit.
We implemented 5\% outlier removal for the 2 test sets, implying only 2 outliers are removed from each test set. 




\section{\fontsize{12}{12}\selectfont Results \& Discussion}
\label{result}

\begin{table*}[h!]
\footnotesize
  \centering
  \caption{Average results for the first 1 cycle.
  \acrshort{rmse} is cycle and \acrshort{trmse} \& \acrshort{tmape} trim 5\% extreme outliers.}
  \label{table_results1}
  \begin{tabular}{p{0.10\linewidth} p{0.07\linewidth} 
  p{0.04\linewidth} 
  p{0.09\linewidth}
  p{0.05\linewidth} 
  p{0.07\linewidth} 
  p{0.04\linewidth} 
  p{0.09\linewidth}  p{0.05\linewidth} 
  p{0.06\linewidth} 
  p{0.07\linewidth} 
}
    \toprule
 \textbf{Model} & \multicolumn{4}{c}{\acrshort{mit} Data (Primary test set)\cite{severson2019data}} & \multicolumn{4}{c}{\acrshort{mit} Data (Secondary test set)\cite{severson2019data}}  & \multicolumn{2}{c}{Average}
 
 \\ \textbf{} & \textbf{\acrshort{rmse} (SD)} & \textbf{\acrshort{trmse}} & \textbf{\acrshort{mape} \% (SD)} & \textbf{\acrshort{tmape}}& \textbf{\acrshort{rmse} (SD)} & \textbf{\acrshort{trmse}} & \textbf{\acrshort{mape} \% (SD)} & \textbf{\acrshort{tmape}} & \textbf{\acrshort{rmse}} $\downarrow$ & \textbf{\acrshort{mape}} $\downarrow$\\      
    \midrule
\acrshort{acltd} \cite{severson2019data} & 243 (0) & 27 & 32.32 (0) & 27.02 & 487 (0) & 369 & 33.23 (0) & 33.18 & 365 (0) & 32.78 (0)
\\

\acrshort{gpt}-6.0 Sol (L) & 323 (43) & 218 & 55.11 (7.98) & 48.43 & 320 (41) & 80 & 20.64 (2.99) & 19.77 & 321
 (42) & 37.88
 (5.49)\\

\acrshort{gpt}-6.0 Sol (M) & 248 (11) & 139 & 35.92 (7.46) & 32.86 & 327 (46) & 129 & 18.73 (0.92) & 18.20 & 287
 (28) & \underline{\textbf{27.33
 (4.19)}}\\
\acrshort{gpt}-6.2 Sol (L) & 259 (8) & 114 & 44.04 (3.25) & 37.31 & 372 (75) & 195 & 22.37 (6.47) & 21.92  & 315
(41) & 38.71
 (4.86)\\
\acrshort{gpt}-6.2 Sol (M) & 240 (70) & 116 & 35.17 (12.19) & 30.77 & 368 (57) & 201 & 22.13 (3.51) & 21.69 & 304 (63) &  28,65
 (7.85) \\

Kimi-K3.1 Pro & 339 (101) & 244 & 49.69 (20) & 47.15 & 346 (14) & 157 & 19.90 (2.27) & 19.24  & 342
 (57) & 33.3
 (11.14)\\
Mistral-Large 1T & 313 (93) & 229 & 42.69 (16.20) & 40.27 & 631 (286) & 280 & 49.74 (29.01) & 48.71  & 472
 (189)  & 46.22
 (22.6) \\
Qwen3.8 27B & 1092 (913) & 479 & 154.91 (112.82) & 122.26 & 429 (32) & 295 & 27.38 (4.58) & 27.10  & 760
 (472) & 91.15 (58.7) \\
\acrshort{gpt}-OSS-20b & 2440 (1404) & 2427 & 404.49 (248.75) & 386.56 & 658 (340) & 534 & 52.13 (38.92) & 51.84  & 1549
 (872) & 228.31
 (143.84) \\

\bottomrule
  \end{tabular}
\end{table*}

\begin{figure}[h!]
\centering
 \begin{subfigure}[b]{0.5\textwidth}
\includegraphics[width=\textwidth]{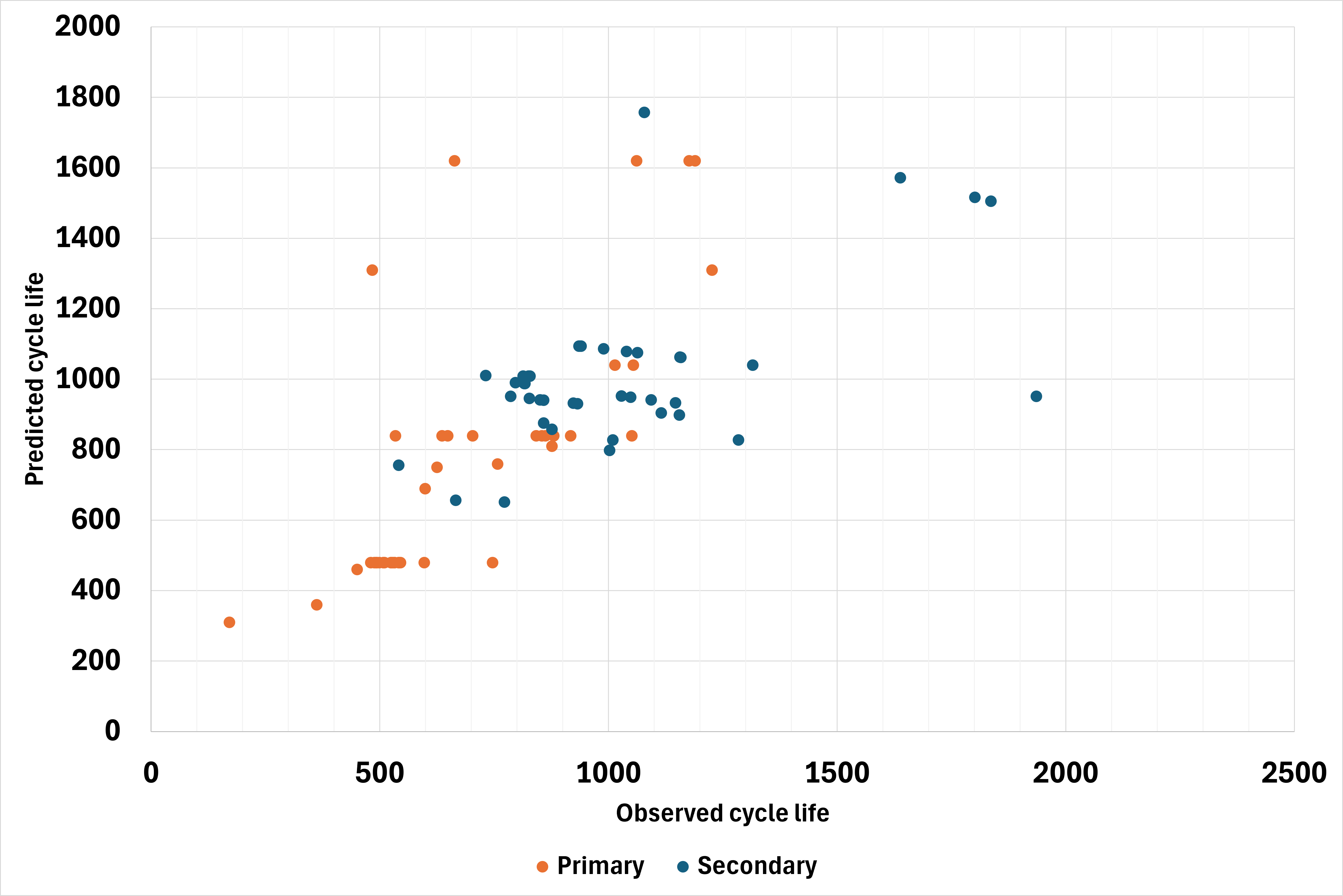}
\caption{Predicted vs observed cycle scatter plot for \acrshort{gpt}-6.0 Sol (\textit{Max}).}
\label{scat1}
 \end{subfigure}

 \begin{subfigure}[b]{0.5\textwidth}
\includegraphics[width=\textwidth]{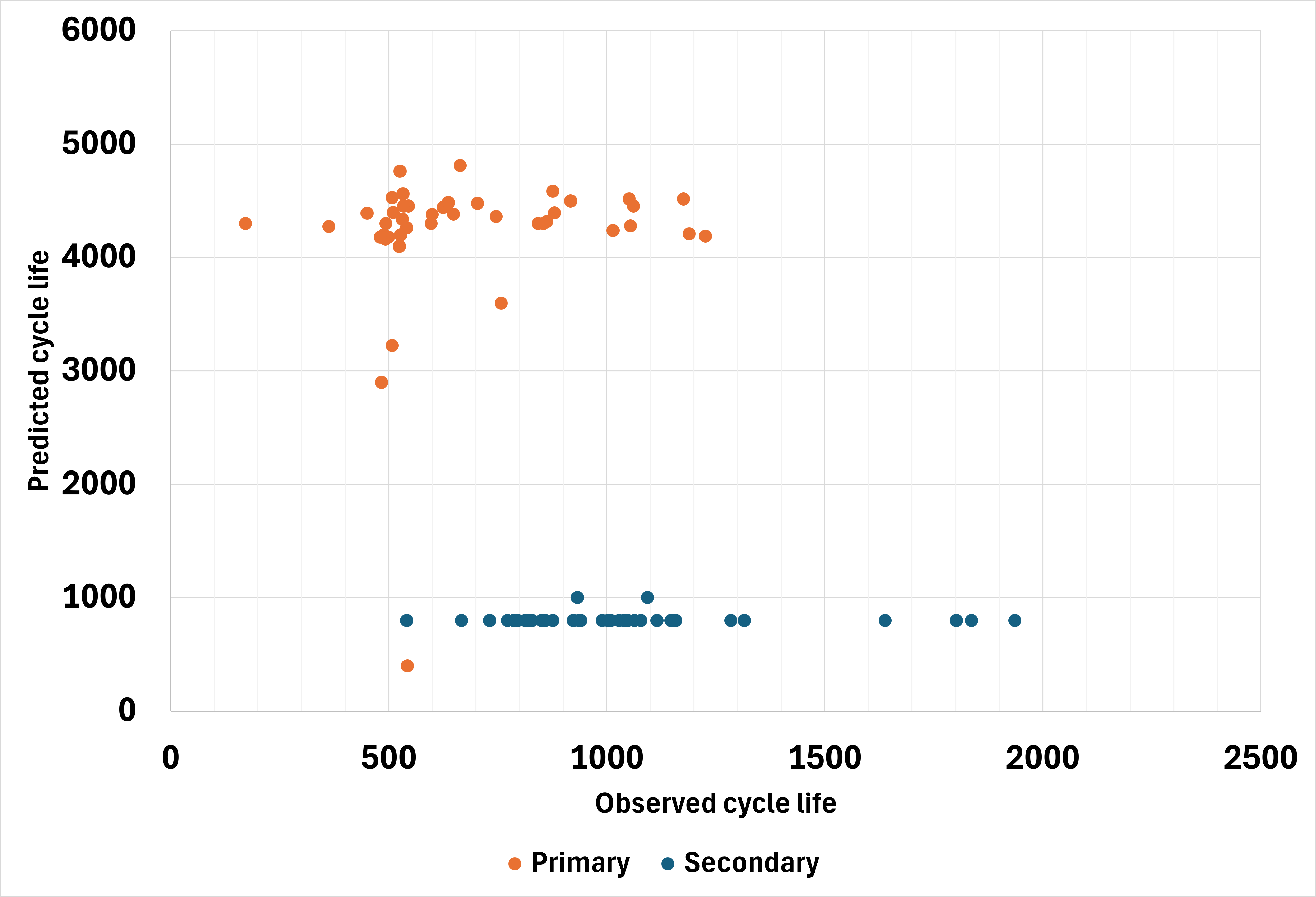}
\caption{Predicted vs observed cycle scatter plot for \acrshort{gpt}-OSS 20b.}
\label{scat2}
 \end{subfigure}

\caption{Predicted vs Observed cycle life scatter plot for the best (\acrshort{gpt}-6.0 Sol (\textit{Max})) \& worst (\acrshort{gpt}-OSS 20b) models.}
 \label{scatter_plot}
\end{figure}

The results are presented in Table  \ref{table_results1}.
We can observe that the \acrshort{llm} with the lowest (bold and underlined) average \acrshort{rmse} (287) and \acrshort{mape} (27.33\%) across the two test sets is \acrshort{gpt}-6.0 Sol (\textit{Max}), making it the best-performing model.
It also has the least variability in its predictions, as seen in the standard deviations.
Meanwhile, the worst-performing \acrshort{llm} is \acrshort{gpt}-OSS-20b with 1,549 cycles and 228.31\% \acrshort{rmse} and \acrshort{mape}, respectively, thereby performing considerably worse than the \acrfull{acltd} baseline.
This is not surprising, given that it is the smallest model.
When compared with \cite{severson2019data}, where they trained a linear model and used 100 cycles, their best scores were about 7.5\% and 10.7\% \acrshort{mape} on the primary and secondary test sets, respectively, 
We can observe a trend in performance based on model size for the open models, which publicly provide their parameter sizes.
This is because performance continues to improve as the model parameters increase from Qwen3.8 with 27 billion parameters, Mistral-Large with 1 trillion and then Kimi-K3.1 Pro with 2.8 trillion parameters.
Besides \acrlong{slm}s (\acrshort{slm}s) being worst performers, they also exhibit the highest variability in standard deviations, making them highly unreliable.
Figure \ref{scatter_plot} depicts the spread of the
predicted versus observed cycle life scatter plot for the best and worst \acrshort{llm}s.
We can observe the huge difference between both, where the clusters for the primary and secondary test sets hardly overlap for \acrshort{gpt}-OSS.

There are advantages to using \acrshort{llm}s for cycle life predictions, as we observed in this work.
These include the domain knowledge stored in the weights of the models for transfer learning and their ability to draw from online non-parameterised (contextual) knowledge, when it is provided.
The contextual knowledge serves as additional information for grounding the predictions, just as it is in retrieval augmented generation (RAG).
Another is that we do not need to manually derive secondary features or transformations as input since the \acrshort{llm}s can use their cross-domain knowledge or programming to make additional inference for the predictions.
This is in contrast to methods, such as in
\cite{severson2019data}, where the predictive ability of models primarily come from features based on transformations of the voltage curves and making reasonably accurate predictions with the lowest errors require including features from all available data streams.

\subsection{ Ablation Studies}

Besides the need to compare our \acrshort{dcot}-as-prefix with plain prompt without explicit domain or \acrshort{cot} reasoning, it was surprising to observe that \acrshort{gpt}-6.0 Sol, released about 2 months earlier than \acrshort{gpt}-6.2 Sol, performed better in this particular task.
Hence, we also evaluated the impact of cutting of online non-parameterised knowledge to ascertain if it was responsible for this performance improvement.

\begin{figure}[t!]
\centering
\includegraphics[width=0.5\textwidth]{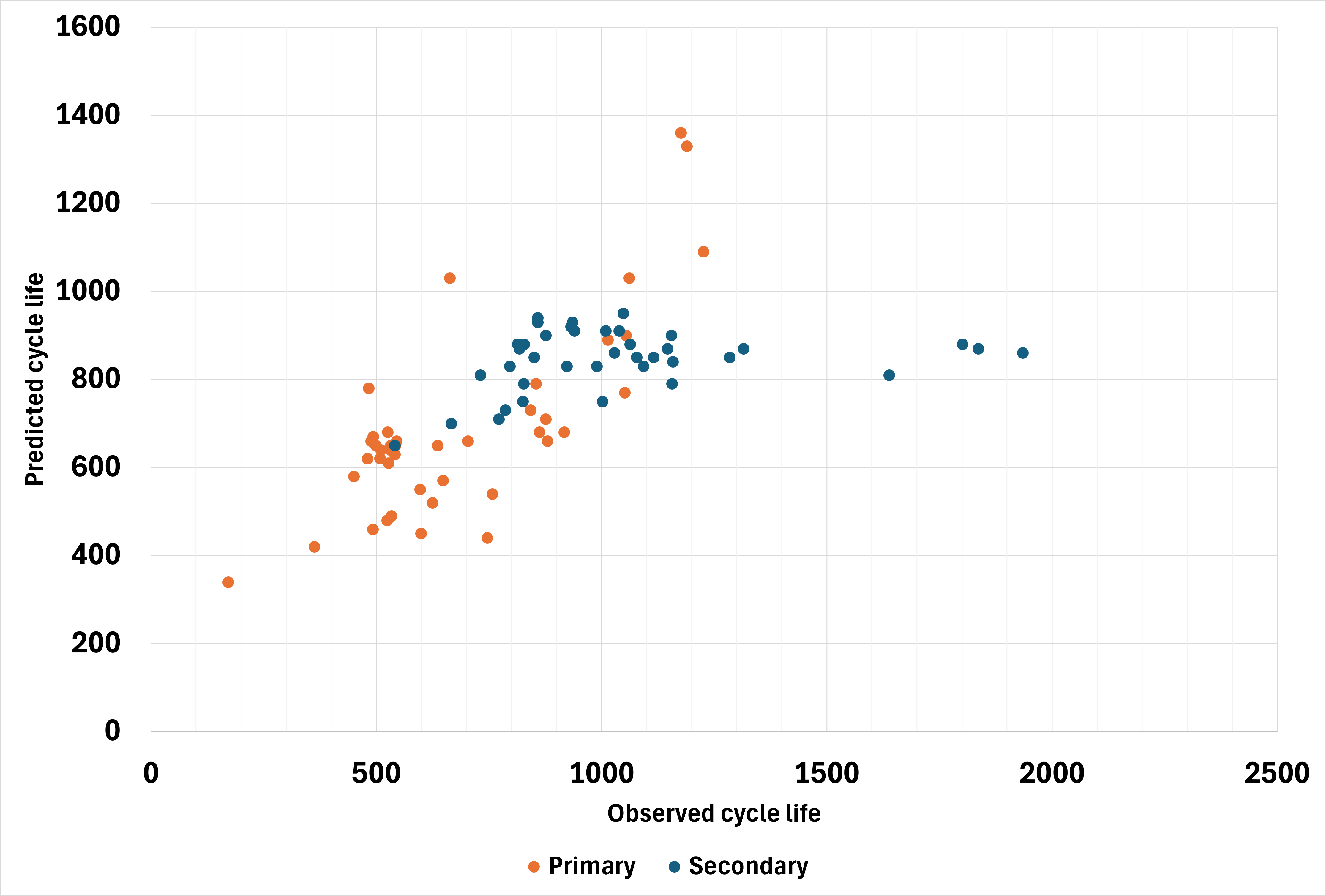}
\caption{Predicted vs Observed cycle scatter plot for \acrshort{gpt}-6.0 Sol (\textit{Max}) without non-parameterised knowledge.} 
\label{ablation_fig}
\end{figure}

As presented in Table \ref{table_ablation}, for the same best \acrshort{llm} \acrshort{gpt}-6.0 Sol (\textit{Max}), (1) plain prompt without \acrshort{dcot} has a worse performance (326 \acrshort{rmse} and 33.8\% \acrshort{mape}) compared to \acrshort{dcot}-as-prefix, (2) removing online non-parameterised knowledge (or web search) hurts performance (277 \acrshort{rmse} and 27.56\% \acrshort{mape}), and (3) the better performance of \acrshort{gpt}-6.0 Sol (\textit{Max}) over \acrshort{gpt}-6.2 Sol (\textit{Max}) is also apparent when we remove online non-parameterised knowledge in both, implying \acrshort{gpt}-6.0 Sol (\textit{Max}) is inherently better at this particular task using only parameterised knowledge.
Figure \ref{ablation_fig} depicts the spread of
the predicted versus observed cycle life scatter plot for \acrshort{gpt}-6.0 Sol (\textit{Max}) without non-parameterised knowledge.

\begin{table*}[h!]
\footnotesize
  \centering
  \caption{Ablation studies results for the first 1 cycle.
  \acrshort{rmse} is cycle and \acrshort{trmse} \& \acrshort{tmape} trim 5\% extreme outliers.}
  \label{table_ablation}
  \begin{tabular}{p{0.10\linewidth} p{0.07\linewidth} 
  p{0.04\linewidth} 
  p{0.09\linewidth}
  p{0.05\linewidth} 
  p{0.07\linewidth} 
  p{0.04\linewidth} 
  p{0.09\linewidth}  p{0.05\linewidth} 
  p{0.06\linewidth} 
  p{0.07\linewidth} 
}
    \toprule
 \textbf{Model} & \multicolumn{4}{c}{\acrshort{mit} Data (Primary test set)\cite{severson2019data}} & \multicolumn{4}{c}{\acrshort{mit} Data (Secondary test set)\cite{severson2019data}}  & \multicolumn{2}{c}{Average}
 
 \\ \textbf{} & \textbf{\acrshort{rmse} (SD)} & \textbf{\acrshort{trmse}} & \textbf{\acrshort{mape} \% (SD)} & \textbf{\acrshort{tmape}}& \textbf{\acrshort{rmse} (SD)} & \textbf{\acrshort{trmse}} & \textbf{\acrshort{mape} \% (SD)} & \textbf{\acrshort{tmape}} & \textbf{\acrshort{rmse}} $\downarrow$ & \textbf{\acrshort{mape}} $\downarrow$\\      
    \midrule
\acrshort{gpt}-6.2 Sol (M) w/o Non-param & 220 (30) & 125 & 34.37 (5.36) & 30.15 & 416 (80) & 248& 24.82 (7.86) & 24.48 & 318
 (55) & 29.6
 (6.63)\\
 \acrshort{gpt}-6.0 Sol (M) w/o Non-param & 205 (43) & 86 & 33.82 (9.07) & 29.81 & 349 (47) & 156 & 21.29 (2.89) & 20.98 & 277
 (45) & \underline{27.56 (6)}
 \\ 
  \acrshort{gpt}-6.0 Sol (M) + Non-\acrshort{cot} & 270 (0) & 121 & 46.61 (0) & 39.79 & 383 (0) & 221 & 20.98 (0) & 20.53 & 326
 (0) & 33.8
 (0) \\ 


\bottomrule
  \end{tabular}
\end{table*}

\subsection{Reasoning Analysis}

Since \acrshort{dcot} reasoning extracts the reasoning of the models, below we present some of these while the artifact are also publicly made available.
We observe in their reasoning the difficulty with predicting from 1 cycle and the mechanism used in making the predictions.

\begin{quote}
\textbf{\acrshort{gpt}-6.0 Sol (\textit{Max})}

"reasoning": "The 80\% endpoint is 0.88 Ah. Each file contains only cycles 0 and 1; cycle 0 reports discharge capacity above the cell’s 1.1 Ah nominal capacity, so it was excluded. One usable cycle cannot establish a capacity-fade trend. I ran a Python forecast anchored to the 806-cycle average reported for comparable fast-charged cells, adjusting for charging-current exposure, high-rate charging near high state of charge, and small temperature and resistance differences. Initial capacity received little weight because early capacity has weak predictive value. These are uncertain total-cycle estimates; no barcode or protocol was matched to an individual published record."
\end{quote}
$\\$

\begin{quote}
\textbf{\acrshort{gpt}-6.0 Sol (\textit{Max}) w/o non-parameterised knowledge}

"reasoning": "The threshold is 0.88 Ah, or 80\% of the 1.1 Ah nominal capacity. Each file contains only cycles 0 and 1. Cycle 0 reports about 1.53–1.57 Ah of discharge, above nominal capacity, so its drop to cycle 1 is not a usable degradation trend. I used cycle 1 as the starting capacity and ran a physics-guided LiFePO4 forecast with square-root capacity loss and a cycling-loss term adjusted for charging-rate exposure, measured resistance, and temperature. No barcode or protocol was used to match a published record. With no observed fade slope, these estimates are uncertain by several hundred cycles or more."
\end{quote}

\begin{quote}
\textbf{\acrshort{gpt}-OSS 20b}

"reasoning":"The APR18650M1A is a LiFePO4 (LFP) cell with a nominal capacity of 1.1Ah. LFP chemistry is well known for long cycle life; industry specifications and field data typically quote $\geq 1,000$ cycles to 80\% capacity and $\geq 2,000$ cycles to 80\% capacity at 100\% depth of discharge. For example, a 1.1Ah LFP cell tested at 25°C with 1C charge and 1C discharge retains 80\% of its initial capacity after roughly 1,000 cycles, while a similar cell can reach 80\% after 2,000 cycles under 100\% DOD conditions. Based on this typical degradation behavior and the limited early cycle data provided, an early cycle life estimate of about 1,000 cycles to reach 80\% of nominal capacity is reasonable."
\end{quote}

\paragraph{Thinking vs domain thinking}
$\\$
Thinking is becoming more prevalent in \acrshort{llm}s by default.
That is why even when we used plain prompt without any inclusion of any \acrshort{cot}, \acrshort{gpt}-6.0 Sol (\textit{Max}) indicated it was thinking about it and provided a reasoning for its predictions still (shown below).
This thinking is more general instead of targeted.
Therefore, it's capability is hindered compared to when we use \acrshort{dcot}, as presented earlier, since \acrshort{dcot} requires the model to explicitly factor in domain knowledge and programming, among other things.

\begin{quote}
\textbf{\acrshort{gpt}-6.0 Sol (\textit{Max}) + Non-\acrshort{cot}}

Estimated cycles to 0.88 Ah (80\% of 1.1 Ah): approximately 800 cycles for each cell. These are separate estimates for the 20 attachments, but the available measurements do not support a reliable ranking between them.
Each file has only two summary entries and no usable capacity-versus-voltage curve. The first entry’s discharge capacity is around 1.55 Ah, far above nominal, so treating the drop to the next entry as a degradation rate would produce a misleading extrapolation. For this cell model, a published study found that early discharge capacity alone had almost no relationship with cycle life; its cohort averaged 806 cycles, with substantial variation. I used that rounded population estimate for every cell, without using barcodes or charging protocols to identify any published cell record. These estimates therefore have low individual confidence
\end{quote}

\section{\fontsize{12}{12}\selectfont Conclusion}
\label{conclusion}

\acrshort{llm}s have general and domain-specific knowledge that make them suitable for battery cycle life prediction, especially in the very challenging case of using only the first cycle.
We showed that \acrshort{dcot}-as-prefix prompt improves model performance.
Also, performance improves with model scale and online non-parameterised knowledge.
This work is based on public test sets, however, future work can include new experimental data that has not been published publicly to further validate this approach.
The best results obtained by \cite{severson2019data} were based on training a model and using the first 100 cycles, hence, it will be valuable to also investigate parameter-efficient finetuning (PEFT) of \acrshort{llm}s and gradually increasing the number of input cycles to ascertain how many cycles are required to achieve similar scores to theirs or even better ones. 
Furthermore, ablating over the different features can be a useful study of the level of impact of each feature.


\section*{Acknowledgment}
The authors
acknowledge the research centre for advanced battery technology (RECAT), COMPetence and ExceLlence in Battery Research and Education for the Transport Sector (COMPEL), and the centre for battery manufacturing, products and systems (MAXBATT) in Sweden.
This work was partially supported by the Wallenberg AI, Autonomous Systems and Software Program (WASP), 
funded by the Knut and Alice Wallenberg Foundation.


\bibliographystyle{apalike}
\bibliography{iai}

\end{document}